%% file: arxiv.tex
\documentclass{article}

\usepackage{iclr2027_conference,times}

\usepackage{amsmath}
\usepackage{amssymb}
\usepackage{mathtools}
\usepackage{bm}
\usepackage[table]{xcolor}
\usepackage{booktabs}
\usepackage{multirow}
\usepackage{tabularx}
\usepackage{graphicx}
\usepackage{xspace}
\usepackage{microtype}
\usepackage{url}
\usepackage{hyperref}
\usepackage{tikz}
\usepackage{comment}
\usepackage{caption}
\usepackage{float}
\usetikzlibrary{arrows.meta,backgrounds,calc,fit,positioning}
    \usepackage[commandnameprefix=ifneeded]{changes} %

\input{math_commands.tex}

\input{tex/macros.tex}

\title{\methodname: Feed-Forward 4D Gaussian Splatting from Dense Tracks}

\author{
\textbf{Leo Segre}$^{1,4}$ \quad
\textbf{Yoad Tewel}$^{1}$ \quad
\textbf{Gal Chechik}$^{1,3}$ \quad
\textbf{Yuval Atzmon}$^{1}$ \quad
\textbf{Yoni Kasten}$^{1,2}$ \\[6pt]
{\normalfont
$^{1}$NVIDIA \quad
$^{2}$Technion -- Israel Institute of Technology \quad
$^{3}$Bar-Ilan University \quad
$^{4}$Tel Aviv University
}
}

\iclrfinalcopy %
\begin{document}

\maketitle
\lhead{}

\noindent
\begin{minipage}{\linewidth}
    \centering
    \includegraphics[width=0.95\linewidth]{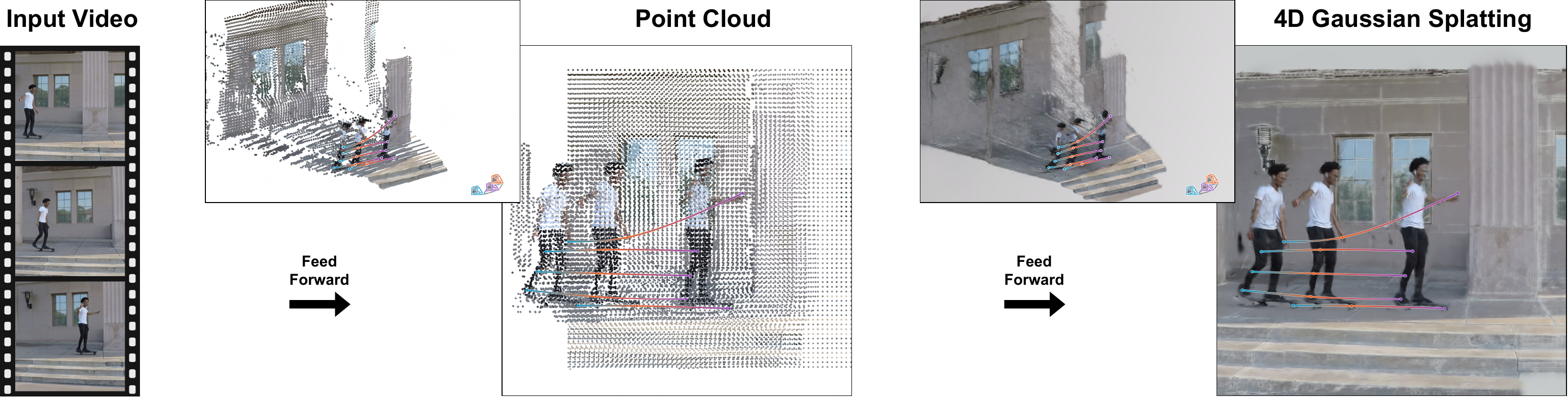}
    \captionof{figure}{\textbf{\method\ overview.} From a monocular video
    (left), frozen tracking and reconstruction models produce dense 3D
    trajectories (middle). A trained network predicts the appearance of one
    Gaussian per trajectory, giving a dynamic scene renderable from novel
    views (right). The pipeline is fully feed-forward. Several time
    instants are composited into each image. See videos at \url{https://research.nvidia.com/labs/par/projects/tracks-to-4dgs/}.}

    \label{fig:teaser}
\end{minipage}
\vspace{0.5em}

\begin{abstract}

\input{tex/00_abstract}
\end{abstract}

\input{tex/01_introduction}
\input{tex/02_related_work}
\input{tex/03_method}

\input{tex/04_experiments}
\input{tex/05_conclusion}
\clearpage

\bibliography{references}
\bibliographystyle{iclr2027_conference}

\appendix
\input{tex/appendix}

\end{document}

%% file: math_commands.tex
\usepackage{amsmath,amsfonts,bm}

\def\eqref#1{equation~\ref{#1}}

\def\1{\bm{1}}

\DeclareMathAlphabet{\mathsfit}{\encodingdefault}{\sfdefault}{m}{sl}
\SetMathAlphabet{\mathsfit}{bold}{\encodingdefault}{\sfdefault}{bx}{n}

%% file: tex/macros.tex
\newcommand{\methodname}{\textsc{TracksTo4DGS}}
\newcommand{\method}{\methodname\xspace}

\definecolor{first}{RGB}{255,204,204}   %
\definecolor{second}{RGB}{255,229,204}  %
\definecolor{third}{RGB}{255,255,204}   %
\newcommand{\fst}[1]{\cellcolor{first}#1}
\newcommand{\snd}[1]{\cellcolor{second}#1}
\newcommand{\trd}[1]{\cellcolor{third}#1}

%% file: tex/00_abstract.tex
Rendering dynamic scenes from monocular video has attracted growing interest, driven by applications in AR/VR, egocentric perception, and embodied AI. The task is challenging, as it requires jointly recovering accurate geometry, motion, and appearance from a single moving viewpoint. Recently, pretrained foundation models for tracking and reconstruction have made remarkable progress on the first two, providing robust 3D geometry and dense correspondences across diverse environments. However, their outputs are point clouds, which lack the representation needed to render high-quality video. We present \method, an architecture that closes this gap by decoupling scene geometry and motion from appearance. Rather than learning temporal dynamics from scratch through an ambiguous rendering loss, \method leverages frozen foundation models to explicitly define the 3D trajectory of each Gaussian, while a dedicated Attribute Network learns only the remaining properties required for high-fidelity rendering. To make dense tracking data computationally tractable, a sparse bottleneck reasons over a compact set of representative trajectories before decoding attributes for the full dense set. By inheriting the robust geometry of these foundation models, \method achieves strong zero-shot generalization. Trained exclusively with a rendering loss on fixed-length egocentric video, a single model improves average PSNR by 3.1\,dB over the strongest baseline across six diverse benchmarks, spanning egocentric, handheld, and object-centric captures, and seamlessly generalizes to unseen video lengths without per-dataset tuning.

%% file: tex/01_introduction.tex
\section{Introduction}
\label{sec:intro}

Dynamic novel view synthesis aims to reconstruct a scene from a casual monocular video such that it can be rendered from novel viewpoints at any moment in time. The task has attracted growing interest, driven by applications in AR/VR, egocentric perception, and embodied AI, where everyday footage is captured by a single moving camera. It is also highly challenging: the scene's geometry, motion, and appearance must all be recovered while each moment is observed from only one viewpoint. Under such sparse observations, camera motion, object motion, and depth are entangled, and many different dynamic scenes can explain a given video equally well.

Existing approaches follow two paradigms, trading off accuracy against efficiency. Per-video optimization methods~\citep{luiten2024dynamic3dgs, wu2024fourdgs, yang2024deformable3dgs} fit a dynamic 3D Gaussian representation~\citep{kerbl2023gaussians} to a given video. They repeatedly render the input frames and update the scene's geometry, motion, and appearance until the renderings match. Since no information is shared across videos and since ambiguous motion must be resolved through this slow iterative process, reconstructing even a short clip often takes minutes to hours. Feed-forward methods~\citep{xu20254dgt,lin2025movies,lin2025dgslrm,yang2026neoverse} amortize this cost by training a network to predict the representation in a single pass. However, they entangle the entire problem: a single network predicts where Gaussians lie, how they move, and how they look. Motion is thus learned either through a rendering loss, which remains ambiguous even when augmented with geometric priors, or from ground-truth 4D supervision, which is available mostly in synthetic or specially captured data. Either way, these models learn temporal dynamics largely from scratch, and their generalization is bottlenecked by video datasets that are far smaller and less diverse than the internet-scale data powering dedicated geometry foundation models~\citep{wang2025vggt,wang2026vggtomega}. 

Meanwhile, foundation models have made remarkable progress on exactly the components that feed-forward 4D methods struggle to learn. Monocular geometry models~\citep{wang2025vggt,wang2026vggtomega} recover depth and camera poses that place each observation in 3D, while dense point trackers~\citep{harley2025alltracker,karaev2025cotracker3} associate observations across time. Combined, they describe the scene's geometry and motion explicitly, and can be lifted to 4D with no renderer in the loop~\citep{kasten2024tracksto4d}. Dense tracking, which once took hours per clip~\citep{xu20254dgt}, is now fast with recent efficient trackers~\citep{harley2025alltracker,karaev2025cotracker3}. However, trackers are limited to provide a dynamic point cloud: it specifies the position of each surface point at every moment, but lacks the extent, opacity, and view-dependent appearance required to render a high-quality video. What is missing is therefore not motion, but a way to turn explicit trajectories into a renderable representation.

We present \method, a feed-forward architecture that closes this gap by decoupling geometry and motion from appearance (Figure~\ref{fig:teaser}). We represent the scene with dynamic 3D Gaussians whose motion is defined explicitly: dense 2D tracks are deterministically lifted to 3D using the depth and camera poses predicted by frozen foundation models~\citep{wang2026vggtomega,harley2025alltracker}, and each lifted trajectory directly serves as the center of a Gaussian throughout the video. An Attribute Network then predicts only what these models do not provide: each Gaussian's covariance, opacity, and view-dependent color. Since motion is given rather than learned, the network is trained on unlabeled videos, supervised solely by how well its renderings match the input frames, without any 4D ground truth. By building on foundation models rather than learning motion from scratch, \method inherits the diversity of their training data and generalizes well to unseen scenes.

While this decoupling makes the learning problem far better posed, implementing it naively, with every dense track as a Gaussian, introduces a major computational challenge. Even a short video yields tens of millions of track points, far exceeding what standard attention mechanisms can process. Our key observation is that nearby points on the same surface tend to move together, so the scene's motion can be described by far fewer tracks than are observed. We therefore design the Attribute Network around a sparse bottleneck: it reasons over a compact set of representative tracks, or \emph{seeds}, together with a low-rank descriptor of their shared motion. The heavy attention and graph operations run only on the seeds, and a lightweight decoder then expands the seed features to assign rendering attributes to every dense track. This keeps computation tractable at full track density and, as we show, allows the model to generalize to video lengths unseen during training.

Extensive evaluations show that this decoupled design generalizes robustly beyond its training data. Trained exclusively on unlabeled egocentric videos of fixed length, a single \method model is evaluated on six benchmarks spanning egocentric, handheld, and object-centric captures, without per-dataset tuning or per-video optimization. It achieves state-of-the-art results, improving average PSNR by 3.1\,dB over the strongest baseline and ranking first in PSNR and SSIM on every evaluated dataset. Moreover, it naturally scales to video lengths unseen during training.

Our contributions are: 
\begin{itemize}
\item Decoupling geometry and motion from appearance in feed-forward 4D Gaussian splatting, allowing it to inherit the robustness of large, pretrained reconstruction and tracking models.
\item Bridging the gap between dense tracking data and efficient feed-forward prediction. Our Attribute Network reasons over a compact sparse bottleneck and a low-rank motion representation, then decodes attributes for tens of millions of track points, enabling seamless generalization to unseen video lengths.
\item State-of-the-art feed-forward dynamic novel view synthesis with strong zero-shot transfer across diverse benchmarks, improving average PSNR by 3.1\,dB over the SOTA feed-forward methods.
\end{itemize}

%% file: tex/02_related_work.tex
\section{Related Work}
\label{sec:related}

\paragraph{Per-video dynamic reconstruction.}
Dynamic radiance fields and Gaussian representations extend static
reconstruction through deformation fields~\citep{park2021nerfies,
park2021hypernerf,pumarola2021dnerf,yang2024deformable3dgs,wu2024fourdgs},
scene flow~\citep{li2021nsff}, persistent moving
Gaussians~\citep{luiten2024dynamic3dgs}, or spatiotemporal
primitives~\citep{yang2024realtime4dgs}.  Fitting them to a monocular video, where viewpoint and scene motion change together, is ill-posed~\citep{gao2022dycheck}, so recent methods rely on learned depth and correspondence priors~\citep{liu2025modgs,wang2025shapeofmotion,lei2025mosca}.

\paragraph{Feed-forward dynamic Gaussian prediction.}
Building on feed-forward static reconstruction~\citep{charatan2024pixelsplat,chen2024mvsplat,zhang2024gslrm,ye2024noposplat}, recent methods predict dynamic Gaussians in a single pass, learning motion either through rendering losses~\citep{liang2024btimer,xu20254dgt} or from explicit 3D motion supervision~\citep{lin2025dgslrm,lin2025movies}. NeoVerse~\citep{yang2026neoverse} further uses such reconstructions to condition novel-trajectory video generation. In all of these, the network that predicts rendering attributes must also recover geometry and motion. \method\ instead takes Gaussian trajectories from frozen predictors and learns only the attributes.

\paragraph{Point tracks for dynamic reconstruction.}
Long-range point tracks~\citep{harley2022pips,doersch2023tapir,karaev2024cotracker,karaev2025cotracker3} constrain motion across frames and are used by reconstruction methods in several ways. Per-video methods optimize Gaussians with shared motion bases~\citep{wang2025shapeofmotion} or attached to a scaffold of depth-lifted tracks~\citep{lei2025mosca}, or use triangulated tracks to guide Gaussian updates before optimization~\citep{yin2025trackersplat}. TracksTo4D~\citep{kasten2024tracksto4d} instead predicts cameras and low-rank dynamic structure from 2D tracks in a single pass. Together, these works show that tracks are a strong signal for dynamic reconstruction.

\paragraph{Pretrained geometry and tracking models.}
DUSt3R~\citep{wang2024dust3r} and VGGT~\citep{wang2025vggt} demonstrate
learned reconstruction of scene geometry from image collections.
MonST3R~\citep{zhang2024monst3r}, CUT3R~\citep{wang2025cut3r}, and
VGGT-\(\Omega\)~\citep{wang2026vggtomega} address geometry estimation
in dynamic scenes. Complementary tracking models recover long-range
correspondences: AllTracker~\citep{harley2025alltracker} produces dense
2D tracks at high resolution, while SpatialTracker and its successor
estimate tracks in 3D~\citep{xiao2024spatialtracker,xiao2025spatialtrackerv2}.
D4RT~\citep{zhang2026d4rt} unifies dynamic reconstruction and tracking
through a query-based model. We build on these advances by combining
VGGT-\(\Omega\) and AllTracker as frozen sources of geometry and
correspondence, with a separate network for Gaussian attribute prediction.

\paragraph{Low-dimensional motion representations.}
Low-rank models have a long history in non-rigid structure from motion,
where they constrain reconstruction through shape bases~\citep{
bregler2000nrsfm} or trajectory bases~\citep{akhter2008trajectory}.
TracksTo4D~\citep{kasten2024tracksto4d} incorporates a low-rank dynamic
structure model into a feed-forward network, and Shape of
Motion~\citep{wang2025shapeofmotion} represents motion through shared
\(\mathrm{SE}(3)\) bases. These works show that natural motion is well
captured by a few bases. We exploit this to make dense tracks tractable.

%% file: tex/03_method.tex
\section{Method}
\label{sec:method}
\input{figures/architecture}

Given a monocular video, our goal is to construct a dynamic 3D representation that enables novel view synthesis without per-video optimization. We build on 3D Gaussian Splatting~\citep{kerbl2023gaussians}, which represents a scene as a set of anisotropic 3D Gaussians rendered by differentiable rasterization. A dynamic Gaussian scene is defined by two distinct components: the time-varying positions of the Gaussians and their physical attributes, namely their spatial extent, opacity, and color. 
Learning both complex dynamics and appearance from scratch using only rendering losses is severely underconstrained. 
While prior methods address this ambiguity by using off-the-shelf depth signals as training losses, we take a fundamentally different approach. We observe that recent monocular geometry and dense tracking models are accurate enough that their outputs, lifted to 3D, capture well the scene's motion. 

We therefore decouple motion from appearance: First, we run frozen off-the-shelf models for monocular geometry and dense tracking on the input video, obtaining per-frame depth, camera poses, and dense 2D pixel tracks. Relying solely on per-frame geometry would instantiate independent point clouds at each time step, destroying the natural continuity of motion. 2D dense tracks solve this by binding a single Gaussian to the same physical world point across frames. Then, we lift tracked pixels into 3D and use them directly as time-varying Gaussian centers. This leaves our network with a single task: construct continuous, renderable surfaces around points with known motion.

More specifically, given the input video frames $\mathcal{I}=\{\mathbf{I}_t\}_{t=1}^{T}$ and the pre-extracted 3D trajectories, we formulate the dynamic scene $\mathcal{G}(t)$ by fixing the Gaussian centers $\boldsymbol{\mu}_g(t)$ directly to these tracked locations. We then use a feed-forward network to predict the remaining properties. The state of the $G$ Gaussians at time $t$ is defined as:
\begin{equation}
  \mathcal{G}(t) = \left\{ \bigl(\boldsymbol{\mu}_g(t), \boldsymbol{\Sigma}_g, \alpha_g, \mathbf{h}_g\bigr) \right\}_{g=1}^{G}, \qquad \boldsymbol{\Sigma}_g = \mathbf{Q}(\mathbf{q}_g) \operatorname{diag}(\mathbf{s}_g^2) \mathbf{Q}(\mathbf{q}_g)^\top.
  \label{eq:gaussian_representation}
\end{equation}
Here, the network predicts the quaternion $\mathbf{q}_g$, scale $\mathbf{s}_g$, opacity $\alpha_g$, and spherical-harmonic color $\mathbf{h}_g$.

In the following sections, we detail each stage of this pipeline, summarized in Figure~\ref{fig:architecture}. Section~\ref{sec:geometry} explains how we construct the dense 3D trajectories that serve as Gaussian centers. Section~\ref{sec:attributes} describes the Attribute Network and how it scales efficiently to dense outputs. Finally, Section~\ref{sec:training} outlines rendering and the training objectives.

\subsection{Constructing Gaussian Trajectories}
\label{sec:geometry}
To obtain the 3D trajectories that define our Gaussian centers, we extract and lift dense 2D tracks using frozen foundation models. For each frame, \(\mathbf{I}_t\), of the input sequence, a monocular geometry model, VGGT-\(\Omega\)~\citep{wang2026vggtomega}, predicts a depth map \(\mathbf{D}_t \in \mathbb{R}^{H \times W}\), camera intrinsics \(\mathbf{K}_t\), camera-to-world rotation \(\mathbf{R}_t\), and camera center \(\mathbf{c}_t\). In parallel, a dense tracking model, AllTracker~\citep{harley2025alltracker}, extracts 2D point trajectories by tracking pixels from a set of \(J\) keyframes bidirectionally across the video window. We denote a 2D track originating from pixel \(p\) in keyframe \(j\) as \(\{\tilde{\mathbf{u}}_{j,p,t}\}_{t=1}^T\), where \(\tilde{\mathbf{u}}_{j,p,t} \in \mathbb{R}^2\) is its continuous 2D image coordinate at time \(t\).

To construct the 3D Gaussian centers, we lift these 2D tracks into world
space using the predicted depth maps and cameras, forming a dense
world-space point map \(\mathbf{P}_t \in \mathbb{R}^{H \times W \times 3}\) for each frame, where the 3D coordinate \(\mathbf{P}_t(x, y) \in \mathbb{R}^3\) at discrete pixel \((x,y)\) is:
\begin{equation}
  \mathbf{P}_t(x, y) = \mathbf{R}_t \left( \mathbf{D}_t(x, y)\mathbf{K}_t^{-1}[x, y, 1]^\top \right) + \mathbf{c}_t.
  \label{eq:point_map}
\end{equation}

We then obtain the corresponding 3D world-space observation of a track at time \(t\),
\(\tilde{\mathbf{x}}_{j,p,t}\), by bilinearly sampling the point map
\(\mathbf{P}_t\) at its continuous 2D position \(\tilde{\mathbf{u}}_{j,p,t}\).

We resolve missing or invalid observations by applying linear interpolation in world space, and we hold the nearest valid position constant outside the valid tracking interval of each track. Tracks lacking any valid observations are entirely discarded. Complete details regarding scale alignment, coordinate normalization, and validity tests are provided in Appendix~\ref{app:geometry_details}. For each retained track from pixel \(p\) in keyframe \(j\), we denote its completed 3D trajectory as \(\mathcal{X}_{j,p} = \{\tilde{\mathbf{x}}_{j,p,t}\}_{t=1}^T\). The full set of valid 3D trajectories across all \(J\) keyframes is \(\mathcal{X} = \{\mathcal{X}_{j,p}\}\).

Each selected trajectory \(\mathcal{X}_{j,p} \in \mathcal{X}\) directly supplies the time-varying center for one Gaussian:
\begin{equation}
  \boldsymbol{\mu}_{j,p}(t) = \tilde{\mathbf{x}}_{j,p,t}.
  \label{eq:dense_centers}
\end{equation}
The Gaussian centers follow these lifted tracks exactly, which fully determines the scene's motion.

\subsection{Predicting Attributes from Seeds}
\label{sec:attributes}

To construct the dynamic scene without per-video optimization, we introduce a feed-forward Attribute Network. Trained across a large dataset of videos, it predicts the remaining attributes of every Gaussian (covariance, opacity, and color) in a single forward pass. Running attention over tens of millions of dense trajectories is prohibitively expensive, so the network instead operates on a sparse set of \emph{seeds}: one representative track per \(8\times8\) keyframe cell, together with the cell's image patch. Processing proceeds in three stages. First, a global transformer aggregates context across the video from the seeds and the scene's shared motion. Second, a local graph network refines these features by exchanging information among nearby seeds that move similarly. Finally, a lightweight decoder expands each seed back to its 64 pixels, predicting attributes for every dense trajectory.

\paragraph{A shared motion descriptor.}
To form the sparse bottleneck, we partition each keyframe into \(8\times8\) pixel cells and represent each valid cell with a single selected trajectory, which we call a \emph{seed}. Let \(\mathbf{x}_{n,t}\) for \(n=1,\ldots,M\) denote the 3D trajectories of the \(M\) seeds (the coverage and selection procedure is detailed at the end of this section). To predict attributes, the network needs a description of each seed's motion. Feeding it every seed's full \(3\times T\) trajectory would be wasteful: points on the same surface move coherently, so the motion of all seeds is highly redundant. Following prior work on non-rigid deformation~\citep{kasten2024tracksto4d}, we instead represent each trajectory by its coefficients on a small set of temporal modes shared across the scene:
\begin{equation}
  \mathbf{x}_{n,t} \approx \mathbf{b}_{n,0} + \sum_{k=1}^{K-1}\mathbf{b}_{n,k}\,c_{k,t}.
  \label{eq:low_rank}
\end{equation}
Here, \(\mathbf{b}_{n,0}\in\mathbb{R}^3\) is the seed's mean position, each shared mode \(c_{k,t}\) describes a pattern of motion over time, and the coefficients \(\mathbf{b}_{n,k}\in\mathbb{R}^3\) specify how seed \(n\) moves along mode \(k\). We obtain the modes by singular value decomposition of the centered seed trajectories, stack them as \(\mathbf{C}=[c_{k,t}]\in\mathbb{R}^{(K-1)\times T}\), and use \(K=4\): the mean position and three modes. This factorization serves only as an input descriptor for the network; the Gaussian centers still follow the full dense trajectories of Equation~\ref{eq:dense_centers}.

\paragraph{Local-to-global token aggregation.}
To predict a seed's attributes, the network must relate its motion to its appearance and local geometry. We therefore take the keyframe where the seed began tracking and extract the RGB colors and log-depth values of its \(8\times8\) cell. We flatten these into patches \(\mathbf{p}^{\text{rgb}}_n\) and \(\mathbf{p}^{\text{depth}}_n\). Together with the seed's mean position and its motion coefficients \(\mathbf{B}_n=[\mathbf{b}_{n,0},\ldots,\mathbf{b}_{n,K-1}]\), these patches form the seed's initial token:
\begin{equation}
  \mathbf{g}_n = \operatorname{Embed}_{g}\!\left[
    \mathbf{p}^{\text{rgb}}_n,\,
    \mathbf{p}^{\text{depth}}_n,\,
    \mathbf{B}_n
  \right].
  \label{eq:seed_token}
\end{equation}

While the seed tokens capture local patch information, the network also needs global temporal awareness. We therefore embed the shared temporal modes \(\mathbf{C}_{1:K,t}\) from Equation~\ref{eq:low_rank}, such that each frame \(t\) contributes a motion token \(\mathbf{m}_t\).
A transformer \(\Phi_{\text{global}}\) processes the seed and motion tokens together with four learned register tokens \(\mathbf{r}_1,\ldots,\mathbf{r}_4\). We keep only its outputs at the seed positions:
\begin{equation}
  \{\mathbf{g}'_n\}_{n=1}^{M} = \Phi_{\text{global}}\bigl(\{\mathbf{g}_n\}_{n=1}^{M},\, \{\mathbf{m}_t\}_{t=1}^{T},\, \{\mathbf{r}_i\}_{i=1}^{4}\bigr)_{1:M}.
  \label{eq:transformer}
\end{equation}
Through attention, each seed combines its own appearance, geometry, and motion coefficients with the behavior of the modes over time. More details are provided in Appendix~\ref{app:implementation}.

\paragraph{Local refinement.}
The global transformer lets every seed attend to every other seed, but it has no explicit preference for seeds on the same surface. Image-grid neighbors are a poor proxy for this: they may lie on different surfaces, and a single surface may be represented by seeds from different keyframes. We therefore build a motion graph in 3D, connecting each seed to its 16 nearest neighbors by mean position \(\mathbf{b}_{n,0}\). Each edge is weighted by both spatial proximity and motion similarity:
\begin{equation}
  w_{nm} = \exp\!\left(
    -\frac{\|\mathbf{b}_{n,0}-\mathbf{b}_{m,0}\|_2^2}{\sigma_p^2}
    -\frac{\sum_{k=1}^{K-1}\|\mathbf{b}_{n,k}-\mathbf{b}_{m,k}\|_2^2}{\sigma_m^2}
  \right),
  \label{eq:motion_graph}
\end{equation}
where \(\sigma_p\) and \(\sigma_m\) control the spatial and motion bandwidths. Two residual EdgeConv blocks~\citep{wang2019dgcnn}, denoted \(\Phi_{\text{local}}\), aggregate the transformer outputs over these weighted edges:
\begin{equation}
  \mathbf{g}''_n = \Phi_{\text{local}}\bigl(\mathbf{g}'_n,\, \{(\mathbf{g}'_m, w_{nm})\}_{m \in \mathcal{N}(n)}\bigr),
  \label{eq:local_refinement}
\end{equation}
where \(\mathcal{N}(n)\) is the neighborhood of seed \(n\). As a result, neighbors that are close in 3D but move differently contribute less, which reduces feature mixing across surfaces.

\paragraph{Dense attribute decoding.}
To achieve high-fidelity rendering, the network must map the enriched sparse features back to the dense pixel level. A point-set decoder \(\Phi_{\text{dec}}\) expands each refined seed feature \(\mathbf{g}''_n\) into 64 child features, corresponding to the individual pixels of its original \(8\times8\) cell. Each child feature is then paired with the dense 3D trajectory \(\mathcal{X}_{j,p}\) tracked from its pixel (Section~\ref{sec:geometry}). Parallel heads process these features to predict the Gaussian attributes: a unit quaternion, positive scales, opacity, and spherical-harmonic coefficients. Rather than predicting appearance from scratch, the network outputs a color residual added to the observed keyframe RGB, which anchors the zeroth-order color to the observation and preserves sharp visual details. This design efficiently yields renderable attributes for tens of millions of dense trajectories while restricting all heavy attention and graph operations to the sparse bottleneck.

\paragraph{Coverage selection and seeds.}
Tracking from multiple keyframes captures surfaces that occlude or become visible over time, but it also produces heavily overlapping trajectories. We eliminate this redundancy using a greedy screen-space coverage test. A dense track is retained only if at least one of its valid observations covers a pixel not already occupied by a previously retained track at that time step. By considering the entire video, a track can still contribute if it covers a newly visible region, even if its other observations overlap existing tracks. This efficiently reduces duplicate coverage without requiring complex 3D surface-identity tests. Further details are provided in Appendix~\ref{app:coverage_details}.

\input{tables/main_results_full}

\subsection{Rendering and Training}
\label{sec:training}

We render \(\mathcal{G}(t)\) from the predicted camera of frame \(t\)
using differentiable Gaussian splatting~\citep{kerbl2023gaussians,
ye2025gsplat}. For a randomly sampled set of frames \(\mathcal{T}\), the
photometric loss is
\begin{equation}
  \mathcal{L}_{\mathrm{photo}}=
  \frac{1}{|\mathcal{T}|}\sum_{t\in\mathcal{T}}
  \left[
    0.8\,\|\hat{\mathbf{I}}_t-\mathbf{I}_t\|_1
    +0.2\left(1-\operatorname{SSIM}
      (\hat{\mathbf{I}}_t,\mathbf{I}_t)\right)
  \right],
  \label{eq:photometric}
\end{equation}
We also regularize opacity and scale using the terms in
Appendix~\ref{app:training_details}.
At inference, trajectory construction and attribute prediction produce
the scene without per-video optimization. At a query time between two input frames, we linearly interpolate each Gaussian's center between its positions at those frames; all other attributes are constant.

%% file: figures/architecture.tex
\begin{figure}[t]
  \centering
  \vspace{-5pt}
  \includegraphics[width=0.95\linewidth]{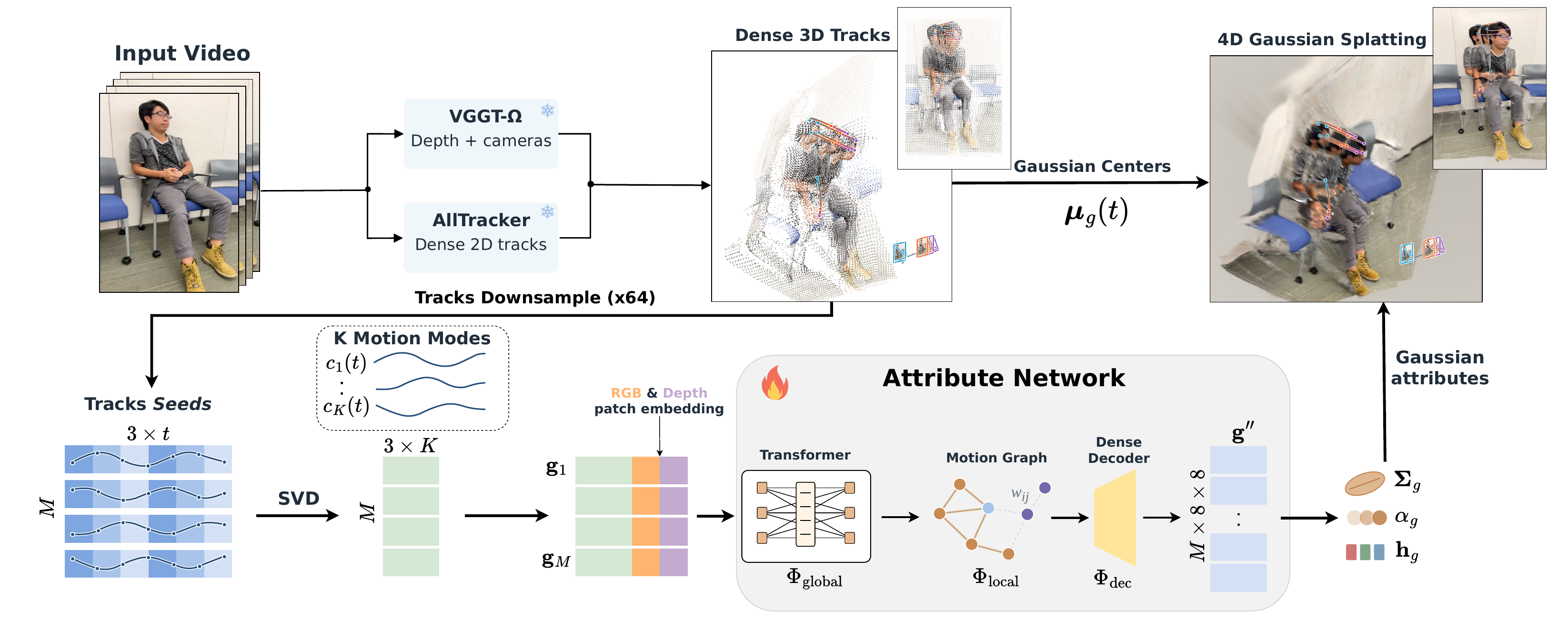}
  \vspace{-5pt}
  \caption{\textbf{Overview of \method.}
  Frozen depth and camera estimates (VGGT-$\Omega$) and dense 2D point tracks
  (AllTracker) are lifted into dense 3D world-space trajectories, which directly
  provide the Gaussian centers $\boldsymbol{\mu}_g(t)$.
  The trajectories are downsampled $64\times$ into $M$ track seeds, and an SVD
  factorizes them into $K$ shared motion modes $c_1(t),\dots,c_K(t)$, giving each
  seed a fixed-size motion descriptor.
  Each seed token $\mathbf{g}_i$ concatenates this descriptor with RGB and depth
  patch embeddings.
  The attribute network fuses the tokens with a global transformer
  $\Phi_{\text{global}}$, refines them over a motion graph $\Phi_{\text{local}}$,
  and a dense decoder $\Phi_{\text{dec}}$ expands each seed into $8\times8$
  Gaussians with time-invariant covariance $\boldsymbol{\Sigma}_g$, opacity
  $\alpha_g$ and color $\mathbf{h}_g$.
  The learned attributes are paired with the fixed trajectories and rendered at
  each time.}
  \label{fig:architecture}
\end{figure}

%% file: tables/main_results_full.tex
\begin{table}[t]
    \centering
    \caption{Novel-view synthesis comparison with state-of-the-art methods on six benchmarks. Protocol details in Section~\ref{sec:experiments}.
\colorbox{first}{\textbf{Best}}, \colorbox{second}{second best} and
\colorbox{third}{third best} are highlighted.}
\vspace{-5pt}
    \label{tab:main_results}
    \setlength{\tabcolsep}{2.5pt}
    \resizebox{\textwidth}{!}{%
    \begin{tabular}{lcccccc||c|cccccc||c|cccccc||c}
      \toprule
      & \multicolumn{7}{c|}{PSNR $\uparrow$}
      & \multicolumn{7}{c|}{SSIM $\uparrow$}
      & \multicolumn{7}{c}{LPIPS $\downarrow$} \\
      \cmidrule(lr){2-8}\cmidrule(lr){9-15}\cmidrule(lr){16-22}
      Method
      & ADT & Aria & TUM & DyC & NVIDIA & Pets & Avg
      & ADT & Aria & TUM & DyC & NVIDIA & Pets & Avg
      & ADT & Aria & TUM & DyC & NVIDIA & Pets & Avg \\
      \midrule
      4DGT
      & \snd{30.29} & \snd{26.39} & 18.26 & \trd{15.17} & \trd{16.18} & 14.46 & \trd{20.12}
      & \snd{0.898} & \snd{0.817} & 0.644 & \trd{0.540} & \trd{0.404} & 0.489 & \trd{0.632}
      & \snd{0.075} & \fst{\textbf{0.137}} & 0.369 & \trd{0.441} & 0.547 & 0.525 & 0.349 \\
      Experts
      & 26.60 & \trd{24.31} & \trd{19.21} & 11.35 & 11.50 & \trd{21.39} & 19.06
      & 0.845 & 0.771 & \snd{0.709} & 0.441 & 0.279 & \trd{0.683} & 0.621
      & 0.106 & \snd{0.168} & \fst{\textbf{0.191}} & 0.543 & 0.605 & \trd{0.270} & \trd{0.314} \\
      MonST3R
      & 24.34 & 21.79 & 18.29 & 11.03 & 12.32 & 16.76 & 17.42
      & 0.798 & 0.716 & 0.676 & 0.448 & 0.391 & 0.627 & 0.610
      & 0.136 & 0.223 & \trd{0.239} & 0.538 & \trd{0.484} & 0.383 & 0.334 \\
      L4GM
      & 23.95 & 21.93 & 17.75 & 12.11 & 15.47 & 21.33 & 18.76
      & 0.744 & 0.734 & 0.633 & 0.517 & 0.340 & 0.626 & 0.599
      & 0.155 & 0.271 & 0.303 & 0.543 & 0.586 & 0.353 & 0.368 \\
      MoVieS
      & \trd{27.66} & 22.80 & \snd{19.58} & \snd{15.22} & \snd{20.87} & \snd{23.34} & \snd{21.58}
      & \trd{0.849} & \trd{0.779} & \trd{0.700} & \snd{0.551} & \snd{0.666} & \snd{0.757} & \snd{0.717}
      & \trd{0.093} & 0.237 & 0.249 & \snd{0.365} & \fst{\textbf{0.172}} & \snd{0.242} & \snd{0.226} \\
      Ours
      & \fst{\textbf{31.63}} & \fst{\textbf{26.45}} & \fst{\textbf{22.53}} & \fst{\textbf{17.36}} & \fst{\textbf{21.89}} & \fst{\textbf{28.11}} & \fst{\textbf{24.66}}
      & \fst{\textbf{0.931}} & \fst{\textbf{0.844}} & \fst{\textbf{0.821}} & \fst{\textbf{0.639}} & \fst{\textbf{0.726}} & \fst{\textbf{0.841}} & \fst{\textbf{0.800}}
      & \fst{\textbf{0.062}} & \trd{0.195} & \snd{0.207} & \fst{\textbf{0.337}} & \snd{0.226} & \fst{\textbf{0.216}} & \fst{\textbf{0.207}} \\

      \bottomrule
    \end{tabular}}
\end{table}

%% file: tex/04_experiments.tex
\section{Experiments}
\label{sec:experiments}

We evaluate \method on six common benchmarks for dynamic reconstruction
from monocular video, spanning real and synthetic capture, egocentric and
handheld cameras, and object-centric and scene-level content. We compare
against feed-forward dynamic Gaussian methods under a common protocol,
separate temporal interpolation from novel-view synthesis where a
benchmark allows it, and ablate the design choices of
Section~\ref{sec:method}.

\paragraph{Datasets.}
We evaluate on \textbf{ADT}~\citep{pan2023adt}, synthetic egocentric
scenes with exact ground truth; egocentric \textbf{Aria} recordings from
AEA~\citep{lv2024aea}, Nymeria~\citep{ma2024nymeria},
Ego-Exo4D~\citep{grauman2024egoexo4d}, and HOT3D~\citep{banerjee2024hot3d};
\textbf{TUM-RGBD}~\citep{sturm2012tum}, handheld indoor sequences with
moving people; \textbf{DyCheck}~\citep{gao2022dycheck}, handheld iPhone
captures with held-out validation cameras, scored with covisibility masks;
\textbf{NVIDIA Dynamic Scenes}~\citep{yoon2020dynamic}, handheld scenes
from a camera rig evaluated monocularly; and the \textbf{pet test set} of
TracksTo4D~\citep{kasten2024tracksto4d}, casual videos of cats and dogs
under non-rigid deformable motion. We use the same train--test split as 4DGT~\citep{xu20254dgt}: training uses
egocentric Aria recordings (Ego-Exo4D, Nymeria, HOT3D, and AEA) and
EPIC-KITCHENS~\citep{damen2022epickitchens}, all captured with head-mounted
cameras, so ADT and Aria are in-domain and the remaining four datasets test
transfer, with NVIDIA and pets furthest from the training data in both camera
motion and content.

\input{figures/qualitative}

\paragraph{Protocol.}
We follow the evaluation protocol of 4DGT~\citep{xu20254dgt}. For ADT, Aria,
TUM-RGBD, and DyCheck we reuse its published input and held-out frames; for
NVIDIA and pets, which 4DGT does not evaluate, we split the frames in the same
way. Each recording is divided into fixed windows; within a window, a
temporally interleaved half of the frames is given as input and the rest are
held out and scored. On the four 4DGT benchmarks, \method processes 51 rather
than 64 inputs per window, but every held-out frame is scored by every method.
NVIDIA and pet clips are short, so all methods use a 24-frame window with 12
input frames. Unlike the other baselines, MonST3R and \method do not receive ground-truth
cameras, so each held-out camera must be placed in the coordinate frame of the
predicted reconstruction before it can be rendered; this step is needed
only for evaluation. \method reconstructs each window from its input frames
alone: VGGT-\(\Omega\), AllTracker, and the Attribute Network never see a
held-out image. To place the held-out cameras, we follow the standard protocol
for methods that predict their own
cameras~\citep{lin2021barf,wang2021nerfmm,fu2024cf3dgs}: each ground-truth
held-out pose is mapped into our frame by a similarity transform fitted on the
input cameras only, and its six pose parameters are then refined against the
held-out image with the reconstruction frozen. The refinement is needed because
PSNR drops sharply under even small misalignment, and it leaves the
reconstruction unchanged. MonST3R places held-out cameras by PnP followed by a
similar photometric refinement. Appendix~\ref{app:alignment} details this
alignment and compares it with alternatives, including camera interpolation,
which uses no held-out pixels; Appendix~\ref{app:protocol} details what each
method receives.

\paragraph{Baselines.}
We compare against five baselines, all run from the pretrained
checkpoints released by their authors. 4DGT~\citep{xu20254dgt} is trained on the same egocentric recordings as
\method, and additionally on handheld phone videos
(ARKitTrack~\citep{zhao2023arkittrack}) and pet videos
(COP3D~\citep{sinha2023cop3d}).
L4GM~\citep{ren2024l4gm} is an object-centric 4D reconstruction model.
MoVieS~\citep{lin2025movies} is trained on a more diverse mix of eight static
and dynamic datasets spanning synthetic, driving, and internet video.
MonST3R~\citep{zhang2024monst3r} predicts per-frame pointmaps of dynamic
scenes. The \emph{Experts} baseline of \citet{xu20254dgt} unprojects the
nearest input frame using Depth Anything V2
depth~\citep{yang2024depthanythingv2}, scale-aligned with
UniDepth~\citep{piccinelli2024unidepth}.

\paragraph{Metrics and implementation.}
We report PSNR, SSIM~\citep{wang2004ssim}, and LPIPS~\citep{zhang2018lpips}
as unweighted means over sequences. All \method results come from a single
checkpoint with no per-dataset tuning. MoVieS is trained with at most 13
input frames; on ADT, Aria, TUM-RGBD, and DyCheck we give it the full
64-frame windows, as for every other baseline, and report a matched
13-frame setting for both MoVieS and \method in
Appendix~\ref{app:movies_native}. On NVIDIA and pets the 12-input windows
fall within its training range. Because \method and 4DGT patchify
on different grids ($8\times8$ versus
$14\times14$), their native rendering
resolutions differ slightly. For a fair comparison, each model renders at
its own resolution and we bilinearly resample our renderings to the
resolution used by the baselines before scoring, so all metrics are
computed on identical pixel grids (Appendix~\ref{app:resolutions}).
Baseline setup details are in Appendix~\ref{app:baselines}.

\input{tables/dycheck_breakdown_color}

\subsection{Results}
\label{sec:results}

\paragraph{Comparison to feed-forward methods.}
Table~\ref{tab:main_results} compares all methods on the six benchmarks.
\method obtains the best average in all three metrics and ranks first
in PSNR and SSIM on every dataset. Two patterns stand out. First, the margin over the baselines widens on the datasets furthest from
egocentric capture: 4DGT, whose training data includes ours, degrades
sharply on TUM-RGBD, DyCheck, NVIDIA, and pets, whereas \method does not.
This holds even on NVIDIA and pets, although 4DGT, unlike \method, was
trained on handheld and pet videos.
Fig.~\ref{fig:qualitative} shows this failure: 4DGT's novel views of both the
NVIDIA and pets scenes dissolve into blur and noise. The difference is what the
two models must learn: 4DGT recovers geometry and motion from rendering
supervision, and that geometry does not transfer; \method takes them from
predictors trained on broad data and only learns appearance.
 Second,
MoVieS is the strongest baseline on the two handheld, object-centric
datasets, which is consistent with its training mix: internet stereo
video, driving, and synthetic dynamic scenes already cover that regime,
whereas \method never sees it. Though trained only on egocentric video, \method outperforms MoVieS there
in PSNR and SSIM, and on Pets also in LPIPS, and surpasses it on every other
dataset.
MoVieS, however, struggles with fast-moving subjects (Fig.~\ref{fig:qualitative}): it renders the truck's windshield transparent and ghosts the dog's head into a doubled face, while \method keeps both intact.

\paragraph{Wide-baseline novel views on DyCheck.}
The DyCheck benchmark is the most demanding setting among our six benchmarks: its test cameras
are placed away from the capture path, so each target view sees the scene
from a substantially different viewpoint, and much of it was never observed
in the input.
Table~\ref{tab:dycheck} isolates these views.
All methods lose several dB relative to views along the input trajectory,
yet \method leads in this setting as well.
Absolute numbers nonetheless remain low for all methods: feed-forward
monocular novel-view synthesis under such large viewpoint changes is far
from solved.

\paragraph{Comparison to per-scene optimization.}
Per-scene methods address the same task at a much higher cost.
Table~\ref{tab:som} compares \method with Shape of
Motion~\citep{wang2025shapeofmotion}, which, like \method, builds on 2D tracks
and monocular depth. It receives ground-truth cameras for the input and
held-out frames, computes its own masks, depth, and tracks from the input frames
only, and uses its default training schedule. Because of its cost, we run it on
a subset of the windows of Table~\ref{tab:main_results} and evaluate \method on
exactly the same windows and targets. On the 51-frame windows of Aria, TUM, and
DyCheck, the two methods are within 0.3\,dB PSNR, and \method has better LPIPS
on all three. On the 12-frame NVIDIA and pets clips, Shape of Motion is ahead by
0.9 and 1.2\,dB PSNR. \method is about 100\(\times\) faster: on one H200, it
reconstructs a 12-frame window in 2.4\,s and a 51-frame window in 6.6\,s,
including tracking and depth and camera estimation
(Appendix~\ref{app:runtime}). For reference, MoVieS, which receives
ground-truth cameras and runs neither tracking nor depth estimation, takes
1.0-1.3\,s. A single forward pass of \method thus approaches the quality of
dedicated per-scene optimization at a small fraction of its cost.

\input{tables/som}

\subsection{Ablations}
\label{sec:ablations}

We ablate the components of \method one at a time
(Table~\ref{tab:ablations}); the full model achieves the highest average
PSNR. All ablations in this section place the held-out cameras by joint
registration (Appendix~\ref{app:alignment}), identically for every variant.
 To test the SVD conditioning, we change its rank from 4 to 1 or 12, or remove it entirely. To test the learned upsampler, we replace it with
simple replication of each seed. To test the choice of geometry predictor,
we replace the depth and cameras of VGGT-\(\Omega\) with those of
Depth Anything~3~\citep{depthanything3}. To test the role of tracks, we replace them with independent per-frame pointmaps, which carry no correspondence across time. Finally, to test the learned Gaussian attributes, two training-free variants assign fixed attributes instead: the color of the pixel where each track starts, a fixed opacity, and either a constant or a depth-scaled radius.
Appendix~\ref{app:ablation_protocol} details the protocols. 

\paragraph{Further ablations.}
We further ablate the Attribute Network and test its robustness to its inputs. Global attention is important:
restricting each seed to attend only to itself lowers quality on every dataset.
The motion graph mainly speeds up training, and the gap without it closes with
longer training. Coverage selection removes 16\% of the Gaussians at the same
PSNR. \method is not tied to a specific tracker: replacing AllTracker with
CoTracker3 at inference, without retraining, performs on par under the same
upsampling, so \method can directly benefit from better trackers. Finally,
without retraining, \method generalizes to input windows twice its training
length, with quality decreasing only gradually. Appendix~\ref{app:further_ablations} details these experiments and reports the
full results.

\input{tables/ablations}

\subsection{Limitations}
\label{sec:limitations}
\method inherits the failure modes of its frozen predictors: depth errors,
lost tracks, and camera drift propagate directly into the trajectories,
though it also benefits directly as these models improve. Attributes are
constant over each window, so temporally varying appearance is not
modeled. Appendix~\ref{app:restrictions} analyzes the cost of these
restrictions. Each window is also reconstructed independently, and both
VGGT-\(\Omega\) and AllTracker rely on future frames, so streaming
reconstruction would require causal geometry and tracking models. We leave
learned trajectory corrections, better completion of lost tracks, linking
Gaussians across windows, and time-varying attributes to future work.

%% file: figures/qualitative.tex
\begin{figure*}[t]
  \centering
  \includegraphics[width=0.95\linewidth]{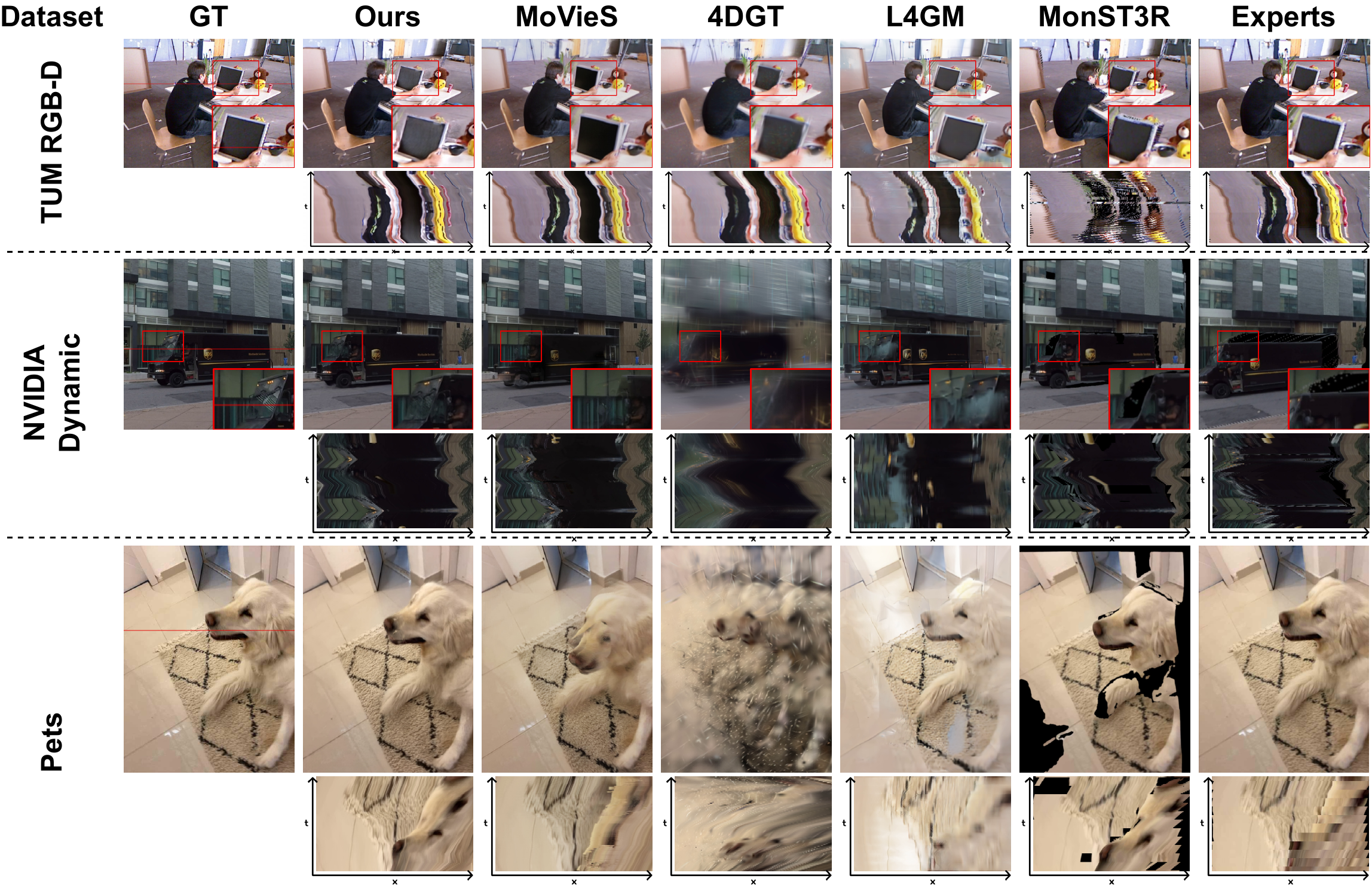}
  \vspace{-5pt}
\caption{\textbf{Qualitative comparison on dynamic scenes.}
For each scene we show a single rendered frame, with a zoomed-in, and an $x$--$t$ slice along the red line marked in GT, which reveals temporal behavior across the whole video. \method yields the best image fidelity and the smoothest motion over time. MonST3R and Experts look plausible in a single
frame, but their $x$--$t$ slices reveal jumpy, stepped video.
Videos of all the scenes: \url{https://tracksto4dgs.github.io}.}
  \label{fig:qualitative}
\end{figure*}

%% file: tables/dycheck_breakdown_color.tex
\begin{table}[t]
    \centering
\caption{DyCheck results by type of target view. \emph{Int.}: held-out
    frames along the input camera path (interpolation in time).
    \emph{NV}: views from separate test cameras placed away from the
    capture path (wide-baseline novel views). \emph{Comb.}: all targets.
    \colorbox{first}{\textbf{Best}}, \colorbox{second}{second best} and
    \colorbox{third}{third best} are highlighted.}
    \label{tab:dycheck}
    \footnotesize
    \setlength{\tabcolsep}{3pt}
    \begin{tabular*}{0.9\linewidth}{@{\extracolsep{\fill}}lccccccccc@{}}
      \toprule
      & \multicolumn{3}{c}{PSNR $\uparrow$}
      & \multicolumn{3}{c}{SSIM $\uparrow$}
      & \multicolumn{3}{c}{LPIPS $\downarrow$} \\
      \cmidrule(lr){2-4}\cmidrule(lr){5-7}\cmidrule(lr){8-10}
      Method 
      & Int. & NV & Comb.
      & Int. & NV & Comb.
      & Int. & NV & Comb. \\
      \midrule
      4DGT
      & \snd{20.36} & \trd{13.31} & \trd{15.17}
      & \trd{0.589} & \trd{0.523} & \trd{0.540}
      & \trd{0.252} & \trd{0.510} & \trd{0.441} \\
      Experts
      & \trd{19.78} & 8.37 & 11.35
      & \snd{0.607} & 0.385 & 0.441
      & \snd{0.244} & 0.652 & 0.543 \\
      MonST3R
      & 16.74 & 9.00 & 11.03
      & 0.573 & 0.406 & 0.448
      & 0.309 & 0.620 & 0.538 \\
      L4GM
      & 18.95 & 9.67 & 12.11
      & 0.543 & 0.511 & 0.517
      & 0.342 & 0.616 & 0.543 \\
      MoVieS
      & 18.43 & \snd{14.10} & \snd{15.22}
      & 0.581 & \snd{0.543} & \snd{0.551}
      & 0.276 & \snd{0.397} & \snd{0.365} \\
      \method{} (ours)
      & \fst{\textbf{23.12}} & \fst{\textbf{15.35}} & \fst{\textbf{17.36}}
      & \fst{\textbf{0.802}} & \fst{\textbf{0.584}} & \fst{\textbf{0.639}}
      & \fst{\textbf{0.176}} & \fst{\textbf{0.395}} & \fst{\textbf{0.337}} \\
      \bottomrule
    \end{tabular*}
\end{table}

%% file: tables/som.tex
\begin{table}[t]
  \centering
  \caption{Comparison with per-scene optimization, on a subset of the windows of
  Table~\ref{tab:main_results}; both methods are scored on the same targets.
  Shape of Motion receives ground-truth cameras. Time is per window on one H200,
  for 12-frame (NVIDIA, Pets) / 51-frame (Aria, TUM, DyCheck) windows. For Shape
  of Motion, it excludes preprocessing (68\,/\,333\,s); for \method, it includes
  tracking and depth and camera estimation.}
  \label{tab:som}
  \setlength{\tabcolsep}{3pt}
  \resizebox{\linewidth}{!}{%
  \begin{tabular}{lc|cccccc|cccccc}
    \toprule
    & Time (s) \(\downarrow\)
    & \multicolumn{6}{c|}{PSNR \(\uparrow\)}
    & \multicolumn{6}{c}{LPIPS \(\downarrow\)} \\
    \cmidrule(lr){3-8}\cmidrule(lr){9-14}
    Method & 12\,/\,51 fr.
    & Aria & TUM & DyC & NVIDIA & Pets & Avg
    & Aria & TUM & DyC & NVIDIA & Pets & Avg \\
    \midrule
    Shape of Motion & 239\,/\,651
    & 29.50 & 20.91 & \textbf{17.25} & \textbf{22.18} & \textbf{29.27} & \textbf{23.82}
    & 0.155 & 0.280 & 0.394 & \textbf{0.193} & \textbf{0.215} & 0.247 \\
    \method & \textbf{2.4\,/\,6.6}
    & \textbf{29.55} & \textbf{21.13} & 16.98 & 21.25 & 28.03 & 23.39
    & \textbf{0.119} & \textbf{0.226} & \textbf{0.370} & 0.237 & 0.218 & \textbf{0.234} \\
    \bottomrule
  \end{tabular}}
\end{table}

%% file: tables/ablations.tex
\begin{table}[t]
  \centering
  \caption{Low-resolution ablations against the control.
  PSNR (dB); Avg is the unweighted mean over six datasets.
  \(\dagger\) Training-free baselines.
  \(\ddagger\) Per-time geometry inputs
  (Appendix~\ref{app:ablation_protocol}).}
  \label{tab:ablations}
  \small
  \setlength{\tabcolsep}{2.5pt}
  \begin{tabularx}{0.9\linewidth}{@{}Xcccccc||c@{}}
    \toprule
    & \multicolumn{7}{c}{PSNR \(\uparrow\)} \\
    \cmidrule(lr){2-8}
    Method & \multicolumn{1}{c}{ADT} & \multicolumn{1}{c}{Aria} & \multicolumn{1}{c}{TUM} & \multicolumn{1}{c}{DyC} & \multicolumn{1}{c}{NVIDIA} & \multicolumn{1}{c}{Pets} & \multicolumn{1}{||c@{}}{Avg} \\
    \midrule
    \method Ours (rank-4) & \textbf{30.181} & \underline{26.154} & \textbf{21.490} & \textbf{16.610} & \textbf{21.484} & \underline{24.002} & \textbf{23.320} \\
    Rank 1 (static conditioning) & 29.976 & 26.058 & 20.920 & 16.149 & 20.980 & 23.805 & 22.981 \\
    Rank 12 & \underline{30.122} & \textbf{26.176} & \underline{21.464} & \underline{16.454} & \underline{21.368} & 23.971 & \underline{23.259} \\
    No SVD conditioning/fitting & 28.776 & 25.091 & 19.820 & 15.115 & 19.885 & 23.006 & 21.949 \\
    Replicate instead of learned upsampler & 28.741 & 25.217 & 20.563 & 15.625 & 21.120 & 23.510 & 22.463 \\
    DA3 depth and cameras & 26.633 & 23.273 & 20.287 & 15.217 & 20.860 & \textbf{25.609} & 21.980 \\
    Independent pointmaps (no tracks)\(\ddagger\) & 22.613 & 21.205 & 17.356 & 12.121 & 15.843 & 18.392 & 17.922 \\
    \midrule
    Fixed splats: constant world radius\(\dagger\) & 22.958 & 21.108 & 16.440 & 13.948 & 19.227 & 20.903 & 19.097 \\
    Fixed splats: one-pixel birth radius\(\dagger\) & 21.810 & 20.112 & 15.872 & 14.535 & 19.328 & 21.150 & 18.801 \\
    \bottomrule
  \end{tabularx}
\end{table}

%% file: tex/05_conclusion.tex
\section{Conclusion}
\label{sec:conclusion}

We presented \method, a feed-forward model that renders dynamic scenes from monocular video by decoupling geometry and motion from appearance: Gaussian trajectories come from frozen tracking and reconstruction models, and a sparse-bottleneck Attribute Network learns only how to render them. Trained solely on unlabeled egocentric video, a single model generalizes across six diverse benchmarks, improving average PSNR by 3.1\,dB over the strongest
baseline. More broadly, our results suggest that feed-forward 4D reconstruction need not learn motion from scratch, and can instead build on foundation models
and improve as they do.

%% file: tex/appendix.tex
\clearpage

\section{Supplementary Videos}
\label{app:videos}

Videos of all evaluation scenes across the six benchmarks are available on an
anonymized web page at \url{https://research.nvidia.com/labs/par/projects/tracks-to-4dgs/}. The same page is
included offline in the supplementary material (\texttt{index.html}, which
opens locally in any browser). For each scene, \method and
all baselines are rendered along the same novel camera path and shown side by
side, next to the nearest input frame for reference. The scenes are
uncurated: every evaluation sequence is included.

\section{Method: Additional Details}
\label{app:method}

Throughout, a \emph{parent} is a coarse AllTracker track (one per
\(8\times8\) tracker cell), its 64 \emph{children} are the full-resolution
convex tracks inside that cell, and dense track \((j,p)\) is the child born at
keyframe \(j\) and pixel \(p\).

\subsection{Geometry Gauge and Trajectory Completion}
\label{app:geometry_details}

Predicted depth and camera translation can differ by a global scale. At the
parent resolution, we robustly triangulate a reference point
\(\bar{\mathbf{x}}_n\) for each parent from its 2D observations and the
predicted cameras. Over the set \(\mathcal{A}\) of visible observations of
well-triangulated tracks, we estimate the positive depth-to-camera scale
\begin{equation}
  \gamma
  =
  \operatorname{median}_{(n,t)\in\mathcal{A}}
  \frac{
    \mathbf{e}_3^\top\mathbf{R}_t^\top
    (\bar{\mathbf{x}}_n-\mathbf{c}_t)
  }{
    \mathbf{D}_t(\mathbf{u}_{n,t})
  },
  \label{eq:app_depth_camera_scale}
\end{equation}
the ratio of triangulated to predicted camera-frame depth, and rescale all
depth maps by \(\gamma\). We then normalize every camera and lifted point with
the same similarity transform
\begin{equation}
  \mathcal{S}(\mathbf{x})
  =
  \eta\,\mathbf{R}_1^\top(\mathbf{x}-\bar{\mathbf{c}}),
  \quad
  \bar{\mathbf{c}}=\frac{1}{T}\sum_t\mathbf{c}_t,
  \quad
  \eta=
  \left(
    \frac{1}{T}\sum_t
    \|\mathbf{c}_t-\bar{\mathbf{c}}\|_2
  \right)^{-1}.
  \label{eq:app_normalization}
\end{equation}
This places the camera centroid at the origin, aligns the world axes with the
first camera, and sets the mean camera radius to one. For nearly stationary
cameras, where this radius is degenerate, the robust extent of the
triangulated point cloud sets the scale instead. Held-out cameras are placed in this frame as described in Appendix~\ref{app:alignment}.

For the motion factorization, each parent's reference position is its robust
triangulation when available, and otherwise the median of its valid
depth-lifted positions. Dense depth is aligned to this normalized geometry by a
single positive scale (no shift), fitted by least squares at the valid parent
birth samples. The full-resolution child tracks are then unprojected with the
aligned depth. A sample serves as an anchor only if the tracker marks it
visible and its position and sampled depth are finite, positive, and in
bounds. We linearly interpolate missing samples between anchors in world
space and hold the nearest anchor outside that interval. A trajectory with no
valid anchor is discarded.

\subsection{Temporal Coverage Ownership}
\label{app:coverage_details}

For parent \(n\), the tracker supplies visibility \(v_{n,t}\) and two
confidence values \(p^{(1)}_{n,t}\) and \(p^{(2)}_{n,t}\). We define the
per-frame and per-track reliabilities
\begin{equation}
  r_{n,t}=v_{n,t}\,p^{(1)}_{n,t}\,p^{(2)}_{n,t},
  \qquad
  \rho_n=\frac{1}{T}\sum_t r_{n,t}.
  \label{eq:app_track_reliability}
\end{equation}
Parents are split at the median of \(\rho_n\) over all parents in the window.
Tracks strictly above the median are processed first across keyframes, in
keyframe birth order; all remaining tracks follow in a second birth-ordered
pass. Let \(\mathcal{O}_t\) denote the screen locations already owned at time
\(t\), and let \(\nu_{j,p,t}=1\) indicate that dense track \((j,p)\) is
visible, finite, and in bounds at \(t\). A child is kept if it reaches an
unowned location at some valid time:
\begin{equation}
  k_{j,p}
  =
  \mathbb{1}\!\left[
    \exists t:\ \nu_{j,p,t}=1
    \ \wedge\
    \min_{\mathbf{y}\in\mathcal{O}_t}
    \|\tilde{\mathbf{u}}_{j,p,t}-\mathbf{y}\|_\infty
    >\varepsilon
  \right],
  \qquad \varepsilon=0.25\ {\rm px}.
  \label{eq:app_coverage}
\end{equation}
The test is evaluated on a supersampled occupancy grid. Each kept child adds
its valid observations to \(\mathcal{O}_t\); occluded observations claim no
coverage. Pooling the child decisions within each \(8\times8\) cell gives the
parent mask used for the SVD and point-set decoding.

\subsection{Token Inputs, Decoder, and Objective}
\label{app:training_details}

Before \(8\times8\) patchification, images are padded to the tracker grid so
that boundary cells preserve exact tracker-to-pixel alignment. Each
Gaussian-parent token has 268 scalar inputs: a flattened \(8\times8\) RGB
patch (192), a flattened log-depth patch (64), the 3D anchor (3), and the
\(K-1=3\) spatial bases (9). The separate 3D anchor intentionally duplicates
the zeroth (static) spatial basis. A learned projection maps this vector to
the transformer width. Spatial, keyframe, temporal, and token-type embeddings
are added to the corresponding token families.

The point-set decoder implements its \(64\times\) expansion with a transposed
1D convolution of kernel size and stride 64 and a learned child-identity
embedding. Equivalently, parent feature \(\mathbf{f}_i\) yields, for child
slot \(r\),
\begin{equation}
  \mathbf{y}_{i,r}
  =
  \mathbf{W}_r\mathbf{f}_i+\mathbf{e}^{\mathrm{child}}_r,
  \qquad r\in\{1,\ldots,64\}.
  \label{eq:app_child_expansion}
\end{equation}

In addition to the photometric loss of Equation~\ref{eq:photometric}, we
regularize opacity and scale over all \(G\) Gaussians:
\begin{align}
  \mathcal{L}_{\alpha}
  &=
  \frac{1}{G}\sum_g\alpha_g,\notag\\
  \mathcal{L}_{s}
  &=
  \frac{1}{G}\sum_g
  \max\!\left(0,\max_{d\in\{x,y,z\}}\log s_{g,d}+1\right),\notag\\
  \mathcal{L}
  &=
  \mathcal{L}_{\mathrm{photo}}
  +10^{-4}\mathcal{L}_{\alpha}
  +10^{-2}\mathcal{L}_{s}.
  \label{eq:app_total_loss}
\end{align}
\(\mathcal{L}_{s}\) penalizes only Gaussians whose largest axis exceeds
\(e^{-1}\) in the normalized units of Appendix~\ref{app:geometry_details}.
Optimization settings are given in Appendix~\ref{app:implementation}.

\section{Implementation Details}
\label{app:implementation}

\paragraph{Architecture.}
The reference configuration processes \(T=51\) frames and seeds bidirectional
tracks every 10 frames, including the final frame, yielding \(J=6\) keyframes.
It uses \(K=4\) trajectory components (one static component and 3 dynamic
modes), an eight-layer transformer of width 512 with eight attention heads and
four register tokens, a 16-nearest-neighbor motion graph with two
graph-refinement blocks, and 64 Gaussian children per retained parent.
\method has 45.5M trainable parameters; VGGT-Omega and AllTracker are kept
frozen.

\paragraph{Training.}
We train for 100K iterations at a maximum image side of 320, then fine-tune
for 20K iterations at \(512\times512\) with a freshly initialized optimizer.
Both stages use Adam with learning rate \(10^{-4}\), a 1,000-step linear
warmup, cosine decay to \(10^{-5}\), and global gradient clipping at 1.0.
Training runs on 16 NVIDIA H100 (80GB) GPUs with one 51-frame sample per GPU
(an effective batch size of 16) in FP32 precision. A single final checkpoint
is used for all benchmarks, without per-dataset tuning.

\paragraph{Code release.}
Code, trained weights, baseline adapters, and evaluation scripts will be made
publicly available.

\section{Evaluation Protocol}
\label{app:experiments}

\subsection{Benchmarks and Metrics}
\label{app:protocol}

We evaluate on the 4DGT suite~\citep{xu20254dgt} (4 ADT, 7 Aria, 3 TUM, and
6 DyCheck sequences), all 8 NVIDIA Dynamic Scenes sequences, and 21 pet clips.
None of them appear in training. On ADT, Aria, TUM, and DyCheck, \method
takes 51 interleaved inputs per 101-frame window; following 4DGT, baselines
receive 64 inputs per 128-frame window. All methods are scored on the same held-out targets. On NVIDIA and Pets, all methods use 12
inputs per 24-frame window and are scored on the held-out odd frames. DyCheck
additionally evaluates held-out camera views. We report PSNR, SSIM, and
LPIPS, using DyCheck covisibility masks for held-out views and full images
otherwise. Metrics are computed on the fixed per-dataset grids of
Appendix~\ref{app:resolutions}. Scenes are weighted equally within each
dataset, and the overall average weights the six datasets equally. Videos of
every evaluation sequence are provided in the supplementary material
(Appendix~\ref{app:videos}).

\subsection{Held-out Camera Alignment}
\label{app:alignment}

4DGT, MoVieS, L4GM, and Experts receive ground-truth cameras for both input and
held-out frames, so their held-out views are aligned with their reconstruction
by construction; on several benchmarks, these ground-truth cameras are
themselves estimated from the full recording, held-out frames included.
MonST3R and \method predict their own cameras, so each held-out camera must be
placed in the frame of the predicted reconstruction before it can be rendered
and scored. This step is needed only for evaluation. Unlike point-cloud
metrics, PSNR drops sharply under even small camera misalignment, even when the
reconstruction itself is accurate. MonST3R places held-out cameras by PnP
followed by photometric refinement against the held-out image. For \method, we
consider three protocols (Table~\ref{tab:alignment}).

\paragraph{BARF alignment (main protocol).} Used for all comparisons with
other methods (Tables~\ref{tab:main_results}, \ref{tab:dycheck}, and
\ref{tab:som}). VGGT-\(\Omega\), AllTracker, and the Attribute Network see only
the input frames. Following the standard protocol for methods that predict
their own cameras~\citep{lin2021barf,wang2021nerfmm,fu2024cf3dgs}, each
ground-truth held-out pose is mapped into the normalized frame of
Equation~\ref{eq:app_normalization} by a similarity transform fitted between
the ground-truth and predicted input cameras. The six pose parameters of each
held-out camera are then refined by minimizing the photometric error against
its image, with the reconstruction frozen. The held-out image
thus positions the camera but never changes the scene.

\paragraph{Camera interpolation.} Also input-only, but uses no held-out pixels
and no ground-truth camera for held-out frames along the input camera path:
each is rendered from a camera interpolated between our predicted cameras of
the two neighbouring input frames. Held-out views
from a different physical camera (DyCheck's test cameras and NVIDIA's camera
rig) cannot be interpolated; their ground-truth poses are mapped by the
similarity transform above, without refinement.

\paragraph{Joint registration (ablations and analyses).} Used for the ablations and analyses (Section~\ref{sec:ablations} and
Appendices~\ref{app:movies_native}, \ref{app:further_ablations},
\ref{app:optimization}, and~\ref{app:restrictions}), where all rows of each table share it.
 On
ADT, Aria, TUM, and DyCheck, VGGT-\(\Omega\) runs jointly on the input and
held-out images of each window (on DyCheck, in chunks that include the held-out
camera views), placing all cameras in one shared frame. Held-out frames are
rendered from the predicted held-out cameras, and trajectories are built from
the input-frame depth and cameras only; AllTracker and the Attribute Network
never see the held-out images. Because VGGT-\(\Omega\) is a joint multi-view
model, the held-out images may affect the predicted input depth. On NVIDIA and
Pets, VGGT-\(\Omega\) sees only the input frames, and held-out frames are
rendered from ground-truth cameras mapped by the similarity transform, without
refinement.

\input{tables/alignment}

\paragraph{Results.} With input-only reconstruction, the average PSNR does not
drop (Table~\ref{tab:alignment}). Camera interpolation, which uses no held-out
pixels, reaches 23.96\,dB, 2.4\,dB above MoVieS, which receives ground-truth
cameras. BARF alignment reaches 24.66\,dB and leads MoVieS on all six datasets.
Individual datasets move in both directions: interpolation is lower than joint
registration on Aria, TUM, and DyCheck, and higher on ADT and Pets.

On NVIDIA and Pets, the reconstruction is identical under all three protocols,
so the differences come only from how the held-out cameras are placed. Joint
registration maps their ground-truth poses by a similarity transform, which
leaves a small registration error between two independently estimated camera
trajectories. BARF alignment corrects it by a median rotation of only
\(0.16^\circ\) on NVIDIA and \(0.33^\circ\) on Pets, yet raises PSNR from 19.54
to 21.89\,dB and from 23.70 to 28.11\,dB. On Pets, interpolating our own cameras
avoids this error without any ground truth and reaches 26.17\,dB; NVIDIA's
held-out views come from other cameras of its rig, so interpolation uses the
same mapping as joint registration. Baselines that receive ground-truth cameras
never face this error.

\paragraph{Did held-out images improve the joint-registration geometry?} To
isolate this, we kept the jointly registered cameras and replaced only the depth
with depth predicted from the input frames alone. PSNR is unchanged on ADT, Aria, and TUM (26.86 vs.\ 26.86\,dB on 12 windows)
and changes by at most 0.2\,dB on DyCheck (6 windows). Joint registration therefore
did not benefit our reconstructions through depth, and the ablations evaluated
under it remain valid relative comparisons.

\subsection{Native and Evaluation Resolutions}
\label{app:resolutions}

4DGT patchifies with the \(14\times14\) grid of its DINOv2
encoder~\citep{oquab2024dinov2}, so its native resolutions are multiples of
14 per side, whereas \method renders at multiples of 16. Preserving the
source aspect ratio under these constraints yields slightly different native
grids for the two models. We compute all metrics on the 4DGT-native grid
(Table~\ref{tab:eval_grids}). Our renderings are resampled bilinearly to this
grid, while 4DGT renderings are scored directly at their native resolution.
On Pets, the evaluation grid is larger than our rendering grid, so our
renderings are upsampled; if anything, this disadvantages \method.

\begin{table}[h]
  \centering
  \caption{Rendering grid of \method, evaluation grid used for all main
  results (4DGT-native), and evaluation grid of the low-resolution ablations
  (Appendix~\ref{app:ablation_protocol}). All grids are height\(\times\)width.}
  \label{tab:eval_grids}
  \small
  \begin{tabular}{lccc}
    \toprule
    Benchmark & \method render & Evaluation & Ablation \\
    \midrule
    ADT, Aria & \(512\times512\) & \(504\times504\) & \(320\times320\) \\
    TUM       & \(528\times704\) & \(504\times672\) & \(256\times320\) \\
    DyCheck   & \(640\times448\) & \(560\times392\) & \(320\times256\) \\
    NVIDIA    & \(512\times512\) & \(504\times504\) & \(224\times448\) \\
    Pets      & \(576\times432\) & \(672\times504\) & \(320\times256\) \\
    \bottomrule
  \end{tabular}
\end{table}

\subsection{Baselines}
\label{app:baselines}

4DGT and MoVieS use their released weights with the supplied input and target
cameras. For MoVieS, cameras are normalized with context-only VGGT, and images
are resized to a maximum side of 518. 4DGT's adapters for MonST3R, Experts,
and L4GM are unpublished, so we reimplemented them from public code. MonST3R
runs its native global alignment (300 iterations), interpolates geometry in
time with SEA-RAFT flow, and localizes each target camera by PnP followed by
camera-only photometric refinement. Experts scale-aligns Depth Anything
V2-Large depth to UniDepth V2-Large, adds StableNormal normals, and splats
the nearest input frame into the target view. L4GM-Calibrated runs L4GM on
full frames at \(256\times256\), maps its canonical Gaussians to the input
cameras with an estimated scale, and renders from the target cameras. Only MonST3R and \method predict their own cameras; held-out camera
localization is described in Appendix~\ref{app:alignment}.

\subsection{Low-Resolution Ablation Protocol}
\label{app:ablation_protocol}

To keep the ablations affordable, all variants in Table~\ref{tab:ablations}
are trained and evaluated at reduced resolution. The control is retrained from
scratch for 100K updates on eight GPUs with one sample per GPU. Like the
main model, it uses rank-4 SVD conditioning (\(K=4\)); it keeps the learned
point-set expansion. All learned variants share the control's seed and
training settings, including a cosine learning-rate schedule defined over 1M
steps, and differ only in the intervention described below.

Every variant is scored on the same target frames at the ablation grids of
Table~\ref{tab:eval_grids}. Table~\ref{tab:ablations} reports ADT, Aria, TUM,
DyCheck (DyC), NVIDIA, and Pets separately; its NVIDIA column averages the
seven scenes other than \emph{DynamicFace}. Each dataset score is an
unweighted mean over its scenes, and Avg is the unweighted mean of the six
dataset scores, computed before rounding.

\paragraph{Conditioning interventions.}
The rank-1 variant keeps only the static SVD component as conditioning. The
no-SVD variant skips SVD fitting, which removes the SVD-derived spatial
inputs, the coefficient tokens, and the motion-graph affinity; its graph is
built from mean valid-frame track positions instead. In both variants,
rendering still uses the time-varying dense tracked centers, so neither makes
the scene static: they remove motion information only from the network's
conditioning.

\paragraph{Independent pointmaps.}
This variant replaces persistent trajectories with an independent pointmap at
every time. The same six keyframes still provide appearance features to the
attribute network. At every other time, the pointmap supplies 3D positions and
a fixed time coordinate, and the decoder predicts colors for a separate
Gaussian cloud with no identity shared across frames. Because each pointmap is
built from the image at its own time, the geometry provider sees the images at
held-out times in the temporal-interpolation benchmarks. On DyCheck it uses
the training-view image at each time and never the held-out novel view. The
track-based gauge of Appendix~\ref{app:geometry_details} is replaced by the
provider's joint depth--camera gauge with track-free normalization. The
variant therefore compares scene representations under full-time geometry
input; it is not a held-out-target test and does not isolate identity alone.

\paragraph{DA3 depth and cameras.}
Source depth and source cameras are both replaced by DA3 predictions. On the
4DGT suite and DyCheck, target cameras are also predicted by DA3 and aligned
to the source gauge through shared source anchors. NVIDIA and Pets keep the
ground-truth target cameras with similarity alignment, as in joint registration (Appendix~\ref{app:alignment}). The variant therefore measures the combined effect of the geometry
provider.

\paragraph{Training-free fixed splats.}
Two heuristic baselines keep the control's dense moving centers and coverage
rule but replace the learned attribute network entirely. They use isotropic
scales, identity rotations, opacity \(\operatorname{sigmoid}(2)\),
birth-pixel RGB, and no view-dependent color. They differ only in the radius:
one sets every world-space scale to \(\exp(-3)\), and the other sets each
Gaussian's scale to a one-pixel footprint in its birth view (from birth depth
and focal length), held fixed over time. No trained weights are used.

\section{Additional Results}
\label{app:additional}

\subsection{MoVieS in Its Native Setting}
\label{app:movies_native}

MoVieS is trained with at most 13 input frames, so evaluating it on 64-frame
windows may put it at a disadvantage. To rule this out,
Table~\ref{tab:ours13_movies13} evaluates both methods on 13-frame chunks of
the same windows, scored on common targets. MoVieS improves in this setting,
as expected. \method also improves, although it was not trained with this
input configuration, and remains ahead on the suite average in all three
metrics. Held-out cameras for \method are placed by joint registration (Appendix~\ref{app:alignment}).

\input{tables/ours_MoVies_setting_color}

\subsection{Further Ablations}
\label{app:further_ablations}

Table~\ref{tab:analysis} reports further ablations, with held-out cameras
placed by joint registration (Appendix~\ref{app:alignment}). Panel~(a) and the
motion-graph ablation use the low-resolution protocol of
Appendix~\ref{app:ablation_protocol} at 100K updates, and panel~(b) uses it at
20K updates. Panels~(c) and~(d) use the full-resolution model of
Table~\ref{tab:main_results}.

\paragraph{Global attention.} Global attention is important: restricting each
seed to attend only to itself, at the same parameter count, lowers quality on
every dataset (Table~\ref{tab:analysis}a).

\paragraph{Motion graph.} The motion graph mainly speeds up training: without
it, the model is 0.22\,dB behind after 10K updates, mostly on the dynamic
DyCheck, NVIDIA, and pets datasets, and the gap closes with longer training.
It adds 3.5\% of the network's parameters.

\paragraph{Coverage selection.} Tracks started from different keyframes often
cover the same surface. With our 0.25\,px radius, coverage selection removes
16\% of the Gaussians at the same PSNR; larger radii remove more Gaussians but
lower PSNR (Table~\ref{tab:analysis}b).

\paragraph{Tracker.} \method is not tied to a specific tracker. We replace
AllTracker with CoTracker3 at inference only, without retraining. CoTracker3
provides no upsampling to full resolution, so we upsample its tracks bilinearly,
and, as a control, also run AllTracker with the same upsampling. Under the same
upsampling, the two trackers perform on par (Table~\ref{tab:analysis}c), so
\method can directly benefit from better trackers.

\paragraph{Window length.} \method generalizes to windows longer than those
seen in training, with quality decreasing only gradually
(Table~\ref{tab:analysis}d). We evaluate on ADT, Aria, TUM, and DyCheck,
excluding DyCheck's held-out cameras, and rescale the frame and keyframe
embeddings to their training range. Time and memory grow faster than the window
length, since longer windows have more keyframes and each keyframe's tracks span
the whole window.

\input{tables/analysis}

\subsection{Per-Window Optimization from Our Tracks}
\label{app:optimization}

To isolate what the Attribute Network adds beyond the tracks, we compare it with
per-window optimization of Gaussians placed on the same tracks, using the same
geometry, trajectories, cameras, and input frames. The Gaussians are optimized
on the window's input frames with the loss of Equation~\ref{eq:photometric}, in
two variants. \emph{Attributes} optimizes all the attributes our network
predicts, with the centers fixed on the tracks. \emph{Attributes + centers}
also optimizes a per-frame offset of every center, so that optimization can
correct the trajectories. We evaluate all windows of
Table~\ref{tab:main_results}, with held-out cameras placed by joint registration
(Appendix~\ref{app:alignment}).

Optimization needs more than ten times our reconstruction time to exceed our
PSNR, and remains worse in SSIM and LPIPS at every budget
(Table~\ref{tab:optimization}). Optimizing the centers reaches a given PSNR
sooner but ends lower after 3K steps, so correcting the trajectories by
optimization does not improve the final quality. On NVIDIA and DyCheck, whose
held-out views come from separate cameras away from the input path, neither
variant reaches our PSNR at any budget.

\begin{table}[h]
  \centering
  \caption{Per-window optimization of Gaussians on our tracks, against a single
  forward pass of \method. Time per window on one H200 for 12\,/\,51 input
  frames, including tracking, depth and camera estimation, and lifting; the
  factor is the slowdown relative to \method.}
  \label{tab:optimization}
  \small
  \setlength{\tabcolsep}{4pt}
  \begin{tabular}{lcccc}
    \toprule
    & Time (s) \(\downarrow\), 12\,/\,51 frames
    & PSNR \(\uparrow\) & SSIM \(\uparrow\) & LPIPS \(\downarrow\) \\
    \midrule
    \method, one forward pass
      & \textbf{2.4\,/\,6.6} & 23.62 & \textbf{0.743} & \textbf{0.212} \\
    \midrule
    Attributes, 100 steps   & 9\,/\,13 (\(\times\)4\,/\,\(\times\)2)     & 21.74 & 0.699 & 0.353 \\
    Attributes, 300 steps   & 22\,/\,28 (\(\times\)9\,/\,\(\times\)4)    & 22.72 & 0.716 & 0.308 \\
    Attributes, 1K steps    & 69\,/\,80 (\(\times\)29\,/\,\(\times\)12)  & 23.51 & 0.722 & 0.270 \\
    Attributes, 3K steps    & 200\,/\,226 (\(\times\)83\,/\,\(\times\)34) & \textbf{24.28} & 0.723 & 0.243 \\
    \midrule
    Attributes + centers, 100 steps & 9\,/\,15 (\(\times\)4\,/\,\(\times\)2)     & 22.28 & 0.707 & 0.335 \\
    Attributes + centers, 300 steps & 23\,/\,32 (\(\times\)10\,/\,\(\times\)5)   & 23.53 & 0.718 & 0.294 \\
    Attributes + centers, 1K steps  & 70\,/\,92 (\(\times\)29\,/\,\(\times\)14)  & 23.88 & 0.711 & 0.278 \\
    Attributes + centers, 3K steps  & 201\,/\,261 (\(\times\)84\,/\,\(\times\)40) & 23.92 & 0.699 & 0.267 \\
    \bottomrule
  \end{tabular}
\end{table}

\subsection{Cost of the Representation's Restrictions}
\label{app:restrictions}

Our representation fixes the Gaussian centers to the lifted tracks and keeps
covariance and color constant over each window. To measure what each
restriction costs, we label every Gaussian from our predicted tracks on the
input frames: whether its track is lost (occlusion), whether its neighborhood
moves non-rigidly (deformation, or tracking or depth error on static content),
how much it rotates, and how much its color changes over time. Each pixel of a
held-out view inherits the labels of the Gaussians that render it, and we
compare PSNR between groups over all windows of Table~\ref{tab:main_results},
with held-out cameras placed by joint registration
(Appendix~\ref{app:alignment}). The model is unchanged; this only analyzes its
errors.

Lost tracks have the largest gap among the common cases
(Table~\ref{tab:restrictions}): where a track is occluded, its center is
interpolated or held fixed, and the network cannot correct it, which costs
4.5--5.3~dB on 14\% of the pixels. Strong deformation and tracking or depth
drift have smaller gaps (3.7 and 3.8~dB) but affect more pixels (21\% and
16\%). Rotation costs 4.3~dB on only 6\% of the pixels, and large appearance
changes, while costly, affect fewer than 5\%. The analysis is correlational,
but the gaps persist when image texture is matched between groups. Correcting
the centers by per-window optimization does not improve the final quality
(Appendix~\ref{app:optimization}), so better completion of lost tracks and
time-varying covariances are the most promising directions for reducing these
errors.

\input{tables/restrictions}

\subsection{Runtime}
\label{app:runtime}

Table~\ref{tab:baseline_timing} reports the time each method takes per window
on a single NVIDIA H200, with all models loaded, reporting the median of 7 runs
after 2 warm-up runs. Reconstruction time is the time to produce the dynamic
scene representation from the input frames, including any tracking, depth, and
camera estimation the method performs; held-out camera placement and evaluation
I/O are excluded. We also report the time including rendering of the window's
held-out views. All methods process identical windows: 12 input frames on
NVIDIA and Pets, and 51 on DyCheck. 

On NVIDIA and Pets, \method reconstructs a window in 2.4\,s. 4DGT and MoVieS
are faster, as they receive ground-truth cameras and run no tracking or depth
estimation, while L4GM, Experts, and the optimization-based MonST3R are slower.
On the 51-frame DyCheck windows, \method is second only to 4DGT in
reconstruction time, and the fastest of all methods once rendering is included.

\begin{table}[H]
  \centering
  \caption{Time per window (seconds) on one NVIDIA H200, with models loaded;
  median of 7 runs after 2 warm-up runs. DyCheck uses 51 input frames, NVIDIA
  and Pets 12.}
  \label{tab:baseline_timing}
  \small
  \setlength{\tabcolsep}{5pt}
  \begin{tabular}{lccc|ccc}
    \toprule
    & \multicolumn{3}{c|}{Reconstruction}
    & \multicolumn{3}{c}{Reconstruction + rendering} \\
    \cmidrule(lr){2-4}\cmidrule(lr){5-7}
    Method & DyCheck & NVIDIA & Pets & DyCheck & NVIDIA & Pets \\
    \midrule
    4DGT    & 0.5   & 0.1   & 0.2  & 7.7   & 0.4   & 0.6  \\
    Experts & 22.0  & 6.4   & 6.0  & 34.1  & 7.3   & 7.9  \\
    MonST3R & 615.6 & 109.5 & 94.9 & 659.0 & 113.5 & 98.4 \\
    L4GM    & 12.4  & 6.2   & 6.2  & 12.9  & 6.2   & 6.2  \\
    MoVieS  & 23.1  & 1.3   & 1.0  & 24.6  & 1.4   & 1.1  \\
    \method & 6.2   & 2.4   & 2.4  & 7.2   & 2.5   & 2.4  \\
    \bottomrule
  \end{tabular}
\end{table}

Table~\ref{tab:runtime} breaks down our reconstruction time, averaged over all
windows of each length: most of it is spent in the frozen tracker, while the
Attribute Network takes about 0.6\,s.

\begin{table}[H]
  \centering
  \caption{Breakdown of the reconstruction time of \method per window, measured
  as in Table~\ref{tab:baseline_timing} and averaged over NVIDIA and Pets
  (12 input frames) and over ADT, Aria, TUM, and DyCheck (51 input frames),
  with rendering speed and peak memory.}
  \label{tab:runtime}
  \small
  \begin{tabular}{lcc}
    \toprule
    & 12 input frames & 51 input frames \\
    & (NVIDIA, Pets) & (ADT, Aria, TUM, DyCheck) \\
    \midrule
    AllTracker (s)               & 1.41 & 4.00 \\
    VGGT-\(\Omega\) (s)          & 0.22 & 1.29 \\
    Lifting (s)                  & 0.19 & 0.71 \\
    Attribute Network (s)        & 0.58 & 0.60 \\
    \midrule
    \textbf{Reconstruction time (s)} & \textbf{2.4} & \textbf{6.6} \\
    \midrule
    Rendering (FPS)              & 440  & 343 \\
    Peak GPU memory (GiB)        & 15.3 & 19.8 \\
    \bottomrule
  \end{tabular}
\end{table}

%% file: tables/alignment.tex
\begin{table}[h]
  \centering
  \caption{PSNR (dB) under three placements of the held-out cameras
  (Appendix~\ref{app:alignment}). MoVieS, the strongest baseline, receives
  ground-truth cameras. \emph{Joint}: VGGT-\(\Omega\) also sees the held-out
  images. \emph{Interp.}\ and \emph{BARF}: the reconstruction uses input frames
  only; \emph{Interp.}\ uses no held-out pixels. On NVIDIA and Pets, our
  reconstruction is identical in all three rows.}
  \label{tab:alignment}
  \small
  \setlength{\tabcolsep}{4pt}
  \begin{tabular}{llcccccc||c}
    \toprule
    Method & Held-out cameras & ADT & Aria & TUM & DyC & NVIDIA & Pets & Avg \\
    \midrule
    MoVieS & Ground truth      & 27.66 & 22.80 & 19.58 & 15.22 & 20.87 & 23.34 & 21.58 \\
    \midrule
    \method & Joint            & 31.56 & \textbf{27.42} & 22.25 & 17.23 & 19.54 & 23.70 & 23.62 \\
    \method & Interp.          & \textbf{33.12} & 27.25 & 21.45 & 16.22 & 19.54 & 26.17 & 23.96 \\
    \method & BARF (main)      & 31.63 & 26.45 & \textbf{22.53} & \textbf{17.36} & \textbf{21.89} & \textbf{28.11} & \textbf{24.66} \\
    \bottomrule
  \end{tabular}
\end{table}

%% file: tables/ours_MoVies_setting_color.tex
\begin{table}[h]
    \centering
    \caption{Matched-input comparison with MoVieS on the 4DGT evaluation
    suite: both methods reconstruct from 13-input chunks and are scored on
    the same targets. Avg weights all 20 sequences equally. Best in
    \textbf{bold}.}
    \label{tab:ours13_movies13}
    \setlength{\tabcolsep}{3pt}
    \resizebox{\textwidth}{!}{%
    \begin{tabular}{lcccc||c|cccc||c|cccc||c}
      \toprule
      & \multicolumn{5}{c|}{PSNR $\uparrow$}
      & \multicolumn{5}{c|}{SSIM $\uparrow$}
      & \multicolumn{5}{c}{LPIPS $\downarrow$} \\
      \cmidrule(lr){2-6}\cmidrule(lr){7-11}\cmidrule(lr){12-16}
      Method
      & ADT & Aria & TUM & DyC & Avg
      & ADT & Aria & TUM & DyC & Avg
      & ADT & Aria & TUM & DyC & Avg \\
      \midrule
      MoVieS
      & 32.46 & 27.62 & 20.30 & 13.70 & 23.31
      & 0.904 & 0.856 & 0.765 & 0.525 & 0.753
      & \textbf{0.042} & \textbf{0.138} & 0.185 & 0.419 & 0.210 \\
      Ours
      & \textbf{32.68} & \textbf{29.62} & \textbf{25.15} & \textbf{16.31} & \textbf{25.57}
      & \textbf{0.937} & \textbf{0.881} & \textbf{0.860} & \textbf{0.606} & \textbf{0.806}
      & 0.051 & 0.147 & \textbf{0.157} & \textbf{0.348} & \textbf{0.190} \\
      \bottomrule
    \end{tabular}}
\end{table}

%% file: tables/analysis.tex
\begin{table}[h]
  \centering
  \caption{Analyses of \method. \textbf{(a)}~Global vs.\ self-only attention.
  \textbf{(b)}~Coverage-selection radius (ours: 0.25\,px).
  \textbf{(c)}~Tracker replaced without retraining.
  \textbf{(d)}~Windows longer than in training, without retraining; time and
  memory relative to 51 frames.}
  \label{tab:analysis}
  \footnotesize
  \setlength{\tabcolsep}{3pt}
  \begin{minipage}[t]{0.40\linewidth}
    \centering
    \textbf{(a)} Global attention\\[2pt]
    \begin{tabular}{lccc}
      \toprule
      & PSNR\(\uparrow\) & SSIM\(\uparrow\) & LPIPS\(\downarrow\) \\
      \midrule
      Full model          & \textbf{23.32} & \textbf{0.730} & \textbf{0.161} \\
      Self-only attention & 22.32 & 0.711 & 0.198 \\
      \bottomrule
    \end{tabular}
  \end{minipage}\hfill
  \begin{minipage}[t]{0.57\linewidth}
    \centering
    \textbf{(b)} Coverage radius\\[2pt]
    \begin{tabular}{lccccc}
      \toprule
      Radius (px)     & None  & \textbf{0.25} & 0.5   & 1     & 2 \\
      \midrule
      PSNR\(\uparrow\) & 22.61 & \textbf{22.62} & 21.98 & 21.68 & 21.37 \\
      Gaussians       & 581k  & 486k  & 203k  & 171k  & 150k \\
      \bottomrule
    \end{tabular}
  \end{minipage}

  \vspace{8pt}
  \begin{minipage}[t]{0.62\linewidth}
    \centering
    \textbf{(c)} Tracker (PSNR\(\uparrow\))\\[2pt]
    \resizebox{\linewidth}{!}{%
    \begin{tabular}{lccccccc}
      \toprule
      & ADT & Aria & TUM & DyC & NVIDIA & Pets & Avg \\
      \midrule
      AllTracker           & \textbf{31.56} & \textbf{27.42} & \textbf{22.25} & \textbf{17.23} & \textbf{19.54} & 23.70 & \textbf{23.62} \\
      AllTracker, bilinear & 31.00 & 27.12 & 21.80 & 17.12 & 19.41 & 23.62 & 23.34 \\
      CoTracker3, bilinear & 30.81 & 26.95 & 21.95 & 16.93 & 19.16 & \textbf{23.80} & 23.27 \\
      \bottomrule
    \end{tabular}}
  \end{minipage}\hfill
  \begin{minipage}[t]{0.35\linewidth}
    \centering
    \textbf{(d)} Window length\\[2pt]
    \begin{tabular}{lcccc}
      \toprule
      Frames           & \textbf{51} & 64 & 75 & 101 \\
      \midrule
      PSNR\(\uparrow\) & 26.18 & 25.64 & 25.17 & 24.52 \\
      Time             & \(\times\)1.0 & \(\times\)1.6 & \(\times\)2.1 & \(\times\)3.4 \\
      Memory           & \(\times\)1.0 & \(\times\)1.4 & \(\times\)1.7 & \(\times\)2.6 \\
      \bottomrule
    \end{tabular}
  \end{minipage}
\end{table}

%% file: tables/restrictions.tex
\begin{table}[h]
  \centering
  \caption{Cost of the representation's restrictions. Held-out pixels are
  grouped by the Gaussians that render them.}
  \label{tab:restrictions}
  \footnotesize
  \setlength{\tabcolsep}{4pt}
  \begin{tabular}{llllc}
    \toprule
    Restriction & Case & Groups compared & Pixels (\%) & PSNR \(\uparrow\) \\
    \midrule
    \multirow{2}{*}{Fixed centers}
      & Lost tracks     & observed / interpolated / held & 84.5 / 5.2 / 9.1 & 23.2 / 18.7 / 17.9 \\
      & Track or depth error & static: rigid / drifting  & 31.3 / 15.9      & 26.3 / 22.5 \\
    \midrule
    \multirow{2}{*}{Constant covariance}
      & Deformation     & moving: mild / strong          & 5.7 / 20.9       & 22.8 / 19.1 \\
      & Rotation        & moving: \(<\!10^\circ\) / \(\geq\!30^\circ\) & 12.2 / 5.8 & 21.7 / 17.4 \\
    \midrule
    Constant color & Appearance change & small / large    & 56.5 / 4.7       & 26.7 / 15.3 \\
    \bottomrule
  \end{tabular}
\end{table}